\documentclass[10pt,twocolumn,letterpaper]{article}

\usepackage[pagenumbers]{wacv}  

\usepackage{amsmath,amsfonts,bm}

\def\eqref#1{equation~\ref{#1}}

\def\1{\bm{1}}

\DeclareMathAlphabet{\mathsfit}{\encodingdefault}{\sfdefault}{m}{sl}
\SetMathAlphabet{\mathsfit}{bold}{\encodingdefault}{\sfdefault}{bx}{n}

\usepackage{colortbl}

\usepackage{fontawesome5}

\definecolor{wacvblue}{rgb}{0.21,0.49,0.74}
\usepackage[breaklinks,colorlinks,allcolors=wacvblue]{hyperref}
\hypersetup{pdftitle={R3DBridge: Structured-Latent Bridge for 3D Restoration},pdfauthor={Haorui Ji and Hongdong Li}}
\usepackage[capitalize]{cleveref}
\crefname{figure}{Fig.}{Figs.}\Crefname{figure}{Fig.}{Figs.}
\crefname{table}{Tab.}{Tabs.}\Crefname{table}{Tab.}{Tabs.}
\crefname{section}{Sec.}{Secs.}\Crefname{section}{Sec.}{Secs.}
\crefname{subsection}{Sec.}{Secs.}\Crefname{subsection}{Sec.}{Secs.}
\crefname{equation}{Eq.}{Eqs.}\Crefname{equation}{Eq.}{Eqs.}

\def\wacvPaperID{1067} 
\def\confName{WACV}
\def\confYear{2027}

\title{R3DBridge: Structured-Latent Bridge for 3D Restoration}

\author{Haorui Ji \qquad Hongdong Li\\
The Australian National University, Australia}

\begin{document}

\twocolumn[{%
\renewcommand\twocolumn[1][]{#1}%
\maketitle
\begin{center}
  \centering
  \captionsetup{type=figure}
  \includegraphics[width=\linewidth]{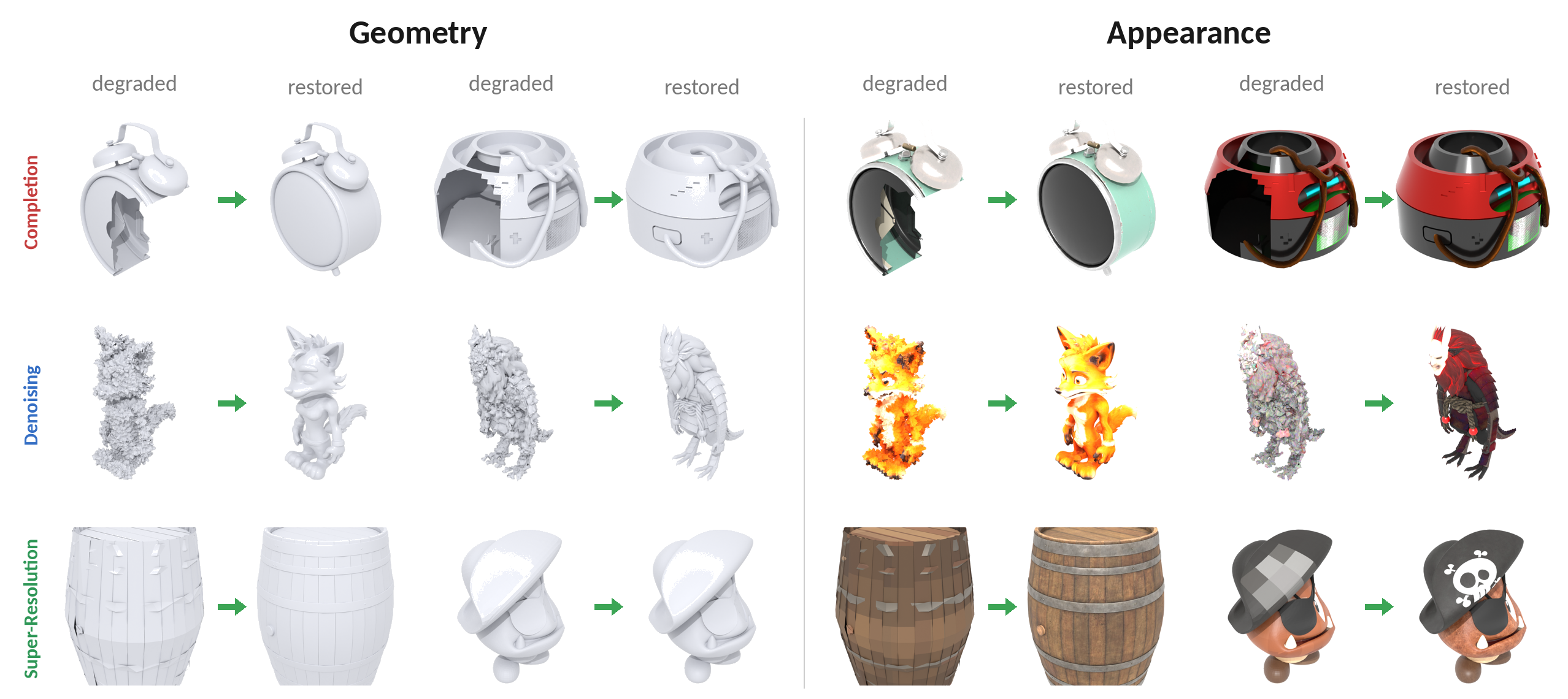}
  \caption{\textbf{Unified 3D restoration with R3DBridge.} A single model restores geometry and appearance across completion, denoising, and super-resolution. For each task, the same degraded and restored assets are shown as clay-shaded meshes and textured 3D Gaussians, revealing the recovered surface detail and appearance.}
  \label{fig:teaser}
\end{center}%
}]

\begin{abstract}
We introduce R3DBridge, the first bridge framework over the full structured latent (SLAT) representation space, adapting a pretrained image-to-3D generator for unified 3D restoration. Generators like TRELLIS build a textured asset by sampling a structured latent from noise in two stages, first a sparse voxel structure and then a per-voxel latent. Yet we often already hold such an asset in degraded form and want to polish it rather than make a new one. Instead of regenerating the target from noise and treating the input as a side condition, R3DBridge starts from the input and transports it across both stages, each bridge initialized from the pretrained generator so its prior carries over. A degraded asset is not a valid SLAT source, so we propose several designs to build an on-manifold latent source, including a light encoder adapter, an active-voxel confidence, and a neutral code for the voxels the input never covers. Trained jointly across completion, denoising, and super-resolution, a single R3DBridge model recovers geometry and appearance jointly, outperforming both prior task-specific methods and same-backbone baselines that regenerate the target rather than transport the input.

\end{abstract}
\section{Introduction}
\label{sec:intro}
3D content generation has advanced rapidly, with generative models producing high-quality textured 3D assets from a single image or a text prompt~\citep{trellis,seed3d,hunyuan3d,triposg,direct3d,clay}. A leading approach, TRELLIS~\citep{trellis}, represents an asset as a structured latent (SLAT) and generates it from noise in two cascaded stages: a sparse voxel structure, followed by a per-voxel latent that decodes to both geometry and appearance. But creating an asset is only half the story. Far more often the asset is already in hand and merely flawed: a scan left with holes, a noisy capture, a coarse or low-poly model. The goal is not to synthesize a new object but to polish the existing one: to complete, denoise, or sharpen it while staying faithful to the input. We refer to this family of tasks as 3D restoration.

Existing 3D restoration methods are built separately with task-specific design, and each falls short in a different way. The most common ones rebuild the asset from noise and feed the input information only as an auxiliary condition~\citep{gena3d,amodal3r}. Since the generation is guided by the input rather than started from it, even the content already present in the input is resynthesized, and may drift from it. Another line operates on multi-view renderings and lifts the result back to 3D~\citep{texture,paint3d,elevate3d,supercarver,restore3d}; working through 2D rather than natively in the 3D representation, this indirect route is prone to multi-view inconsistency. Others focus only on geometry and leave appearance to a separate texturing stage~\citep{diffcomplete,patchcomplete,pointr}.

Considering that a degraded asset already carries the object's overall shape and much of its appearance, a natural approach is to start from the input instead of pure noise: a \emph{bridge}, a generative process that transports one distribution to another. In image tasks like inverse problems and dense prediction, such designs already demonstrate effectiveness and outperform their noise-initialized counterparts~\citep{i2sb,ddbm,bbdm,dpbridge}. In 3D, though, existing bridges are built upon geometry-only representations~\citep{bridgeshape,p2pbridge,detailgen3d} and fall short of recovering appearance. No prior work has brought a learned bridge to the SLAT representation. Realizing one natively in 3D is nontrivial, for two reasons at different levels. First, at the representation level, the endpoints must share a support: a 2D bridge operates on a fixed pixel grid, but a degraded 3D asset and its clean target occupy different active voxels, leaving no common coordinate set to transport along. Second, at the source level, even on a shared support the degraded input is not directly a valid, on-manifold source for the pretrained generator; its features must be turned into one before the bridge can start from them.

To address these gaps, we propose R3DBridge, the first bridge framework over the full SLAT representation space for unified 3D restoration. \cref{fig:teaser} gives a high-level overview of R3DBridge and illustrates its effectiveness across all three restoration tasks (completion, denoising, and super-resolution). Our key idea is to repurpose a pretrained image-to-3D generator as a restoration bridge, so it inherits a strong 3D prior rather than learning one from scratch. We resolve the representation-level obstacle by casting the bridge in SLAT, whose two-stage factorization supplies the shared support a naive 3D bridge lacks: a sparse-structure bridge $\mathcal{G}_{\mathrm{S}}$ fixes the active voxels, on which a structured-latent bridge $\mathcal{G}_{\mathrm{L}}$ transports the per-voxel latent. We then resolve the source-level obstacle by constructing a valid, on-manifold source for the second bridge; the source alone then determines what to restore.

Our contributions are summarized as follows:
\begin{itemize}
  \item We introduce R3DBridge, which adapts a pretrained image-to-3D generator as a 3D-to-3D bridge, transporting a degraded asset directly to its clean target across both geometry and appearance.
  \item We identify two obstacles to building a bridge natively in 3D and resolve them at different levels: at the representation level we cast the bridge in SLAT so the two endpoints share an active-voxel support, and at the source level we turn the degraded input into a valid, on-manifold source via a light encoder adapter, a neutral code for unobserved voxels, and a per-voxel confidence.
  \item A single R3DBridge model spans completion, denoising, and super-resolution, outperforming prior task-specific methods and same-backbone alternatives while matching specialist models trained on each task alone.
\end{itemize}

\section{Related Work}
\label{sec:related}
\paragraph{Image-to-3D Generation.}
3D generation is increasingly cast as generation in a learned latent space. One family represents an asset as a \emph{vecset}, an unordered set of latent vectors from a shape VAE~\citep{clay,triposg,direct3d,hunyuan3d}; another anchors \emph{structured} latents to a sparse voxel grid, as in TRELLIS's SLAT~\citep{trellis,trellis2}, which jointly models geometry and appearance. Feed-forward models~\citep{instantmesh,lgm} regress 3D directly. All take an image as input; a separate line edits an existing asset in latent space~\citep{voxhammer}, but none restores a degraded one.

\paragraph{3D Restoration.}
Prior 3D restoration is built one task at a time and rarely handles geometry and appearance together. \emph{Completion} uses point-cloud transformers~\citep{pointr,adapointr}, point-voxel diffusion~\citep{pvd}, and voxel/patch priors~\citep{diffcomplete,patchcomplete}; on SLAT, GENA3D~\citep{gena3d} and Amodal3R~\citep{amodal3r} regenerate from noise, treating the input only as a condition. \emph{Denoising}~\citep{scoredenoise,p2pbridge} and \emph{super-resolution/refinement}~\citep{detailgen3d,supercarver,elevate3d} are likewise single-task and geometry-centric, leaving 3D appearance restoration largely unexplored. Concurrent Axolotl3D~\citep{axolotl3d} unifies these by \emph{conditioning} a pretrained generator on multi-modal cues but recovers geometry only. R3DBridge instead transports the input in native SLAT with one task-agnostic model.

\paragraph{Diffusion and Flow Bridges.}
Bridges map one data distribution onto another instead of starting from noise, letting a model reuse a pretrained backbone~\citep{stochinterp,dsb}. In 2D, I2SB~\citep{i2sb}, DDBM~\citep{ddbm}, BBDM~\citep{bbdm}, DPBridge~\citep{dpbridge}, and FrameBridge~\citep{framebridge} show that starting from the data beats starting from noise for restoration and translation, restoration-specific variants~\citep{indi,irsde} learn a direct degraded-to-clean map, and deterministic flow-matching counterparts~\citep{depthfm,crossflow} reach the same goal in few steps by reusing a pretrained generator. All operate in a single 2D latent. In 3D, BridgeShape~\citep{bridgeshape} builds a Schr\"odinger bridge for category-specific shape completion with its own autoencoder, transporting geometry alone. Ours is a flow-matching bridge in the SLAT space of a pretrained image-to-3D generator, spanning both stages and recovering geometry and appearance jointly.

\section{Preliminaries}
\label{sec:preliminaries}

\subsection{Structured Latent Representation}
R3DBridge builds on the SLAT representation~\citep{trellis}, which represents a 3D asset as a set of feature-coordinate pairs:
\begin{equation}
    \{(\bm{z_i}, \bm{p_i})\}^L_{i=1},
    \quad \bm{p_i} \in \{0,\dots,N-1\}^3,
    \quad \bm{z_i} \in \mathbb{R}^{8},
\end{equation}
where $\bm{p_i}$ indexes an active voxel on an $N^3$ grid and $\bm{z_i}$ is the associated latent, with $L\ll N^3$. The generation pipeline follows two cascaded stages. Stage one produces the spatial arrangement of active voxels $\{\bm{p_i}\}^L_{i=1}$, while stage two derives the corresponding latents $\{\bm{z_i}\}^L_{i=1}$ that encode both geometry and appearance characteristics.

\subsection{Flow Matching and Diffusion Bridges}
Flow matching~\citep{flowmatching,rectifiedflow} models the continuous transport between distributions. It learns a time-dependent velocity field that carries samples of a source distribution $x_0$ to a target one $x_1$ along a deterministic, typically straight path.
\begin{equation}
    x_t=(1-t)\,x_1+t\,x_0, \quad  t\in[0,1].
\end{equation}
Generation is the special case in which the source is pure noise ($x_0 \sim \mathcal{N}(\mathbf{0}, \mathbf{I})$).

On the other hand, diffusion bridge~\citep{i2sb,ddbm,bbdm} realizes the same transport as a stochastic process. It inherits the spirit of Schr\"odinger or Brownian bridges, modifying a traditional diffusion process to pin its two endpoints to a source and a target distribution, rather than to noise and data.

The two paradigms essentially describe the same probability transport in different forms, where for flow matching, it is deterministic, and for the diffusion bridge, it is stochastic. Since a noise source is just one special instance of this transport, a pretrained flow-matching generator is itself a (noise-to-data) bridge and shares the exact parameterization a data-to-data bridge needs. Converting it therefore requires no architectural change: we swap its noise source for a data source and fine-tune the velocity to the new endpoints, so its prior carries over rather than being learned from scratch.

\section{Method}
\label{sec:method}

\subsection{Problem Formulation}
Let $O^\star$ be a clean 3D asset and $O=\mathcal{T}(O^\star)$ a degraded observation of it, where the corruption $\mathcal{T}$ is one of completion, denoising, or super-resolution. Given only $O$, we seek to recover $O^\star$, restoring both its geometry and appearance.

\subsection{3D Restoration Bridge}
\begin{figure*}[t]
\centering
\includegraphics[width=\linewidth]{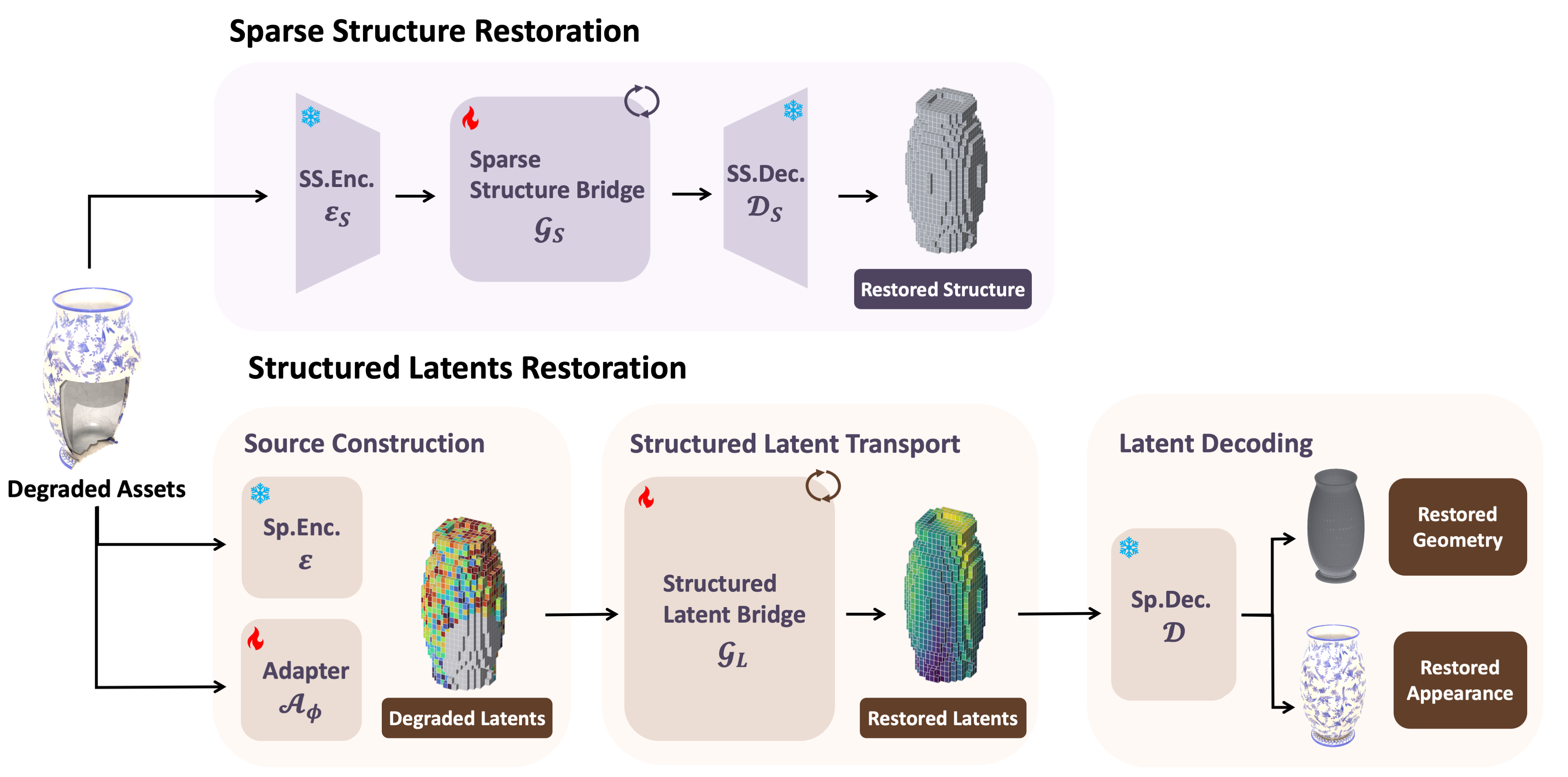}
\caption{\textbf{Overview of R3DBridge.} Two cascaded bridges recover a clean asset from a degraded one through transport mechanism. \emph{Sparse-Structure Bridge:} the encoded occupancy is transported by $\mathcal{G}_{\mathrm{S}}$ and decoded by $\mathcal{D}_{\mathrm{S}}$ into the active voxels. \emph{Structured-Latent Bridge:} on this shared support we build a per-voxel source (frozen encoder $\mathcal{E}$ with a light adapter; unobserved voxels take a neutral code, each voxel a confidence), transport it with $\mathcal{G}_{\mathrm{L}}$, and decode the refined latents with frozen decoders $\mathcal{D}$ into a mesh (geometry) and 3D Gaussians (appearance). Both bridges are warm-started from the pretrained generator and fine-tuned, where all encoders and decoders remain frozen.}
\label{fig:pipeline}
\end{figure*}

Bridge theory requires the source and target distribution to be defined on a shared support, which a raw 3D representation like mesh or point cloud lacks, since their cardinality and topology differ between the degraded and clean asset. Therefore, we cast the restoration in SLAT space, where all assets lie on a common voxel grid. As shown in the overview in \cref{fig:pipeline}, R3DBridge follows the two-stage generation pipeline but turns each stage's noise-to-data generator into a data-to-data bridge that starts from the degraded asset instead of noise. In the following sections, we provide a detailed analysis of each component of our framework.

\subsection{Sparse Structure Bridge}
In the first stage, the sparse-structure bridge $\mathcal{G}_{\mathrm{S}}$ recovers the clean active voxels $\{\bm{p_i}\}$ from the degraded input. We represent the active voxels as a dense binary occupancy grid $\mathrm{vox}(\cdot)\in\{0,1\}^{N^3}$ and compress it with the sparse-structure encoder $\mathcal{E}_{\mathrm{S}}$ into a low-resolution latent $S\in\mathbb{R}^{(N/4)^3\times8}$. The bridge runs in this latent, with the degraded and clean occupancies encoded as its source and target:
\begin{equation}
    S_0 = \mathcal{E}_{\mathrm{S}}(\mathrm{vox}(O)), \qquad S_1 = \mathcal{E}_{\mathrm{S}}(\mathrm{vox}(O^\star)).
\end{equation}
Since the occupancy is compressed to a fixed-size latent, $S_0$ and $S_1$ lie in the same space even when their occupied voxels differ, giving the bridge the shared support it needs. $\mathcal{G}_{\mathrm{S}}$ transports $S_0$ to $S_1$, and $\mathcal{D}_{\mathrm{S}}$ decodes the result into an occupancy grid, which we convert back to the active voxels $\{\bm{p_i}\}$. A single transport handles every corruption, growing structure where the input is incomplete and removing it where spurious.

\subsection{Structured Latent Bridge}
In the second stage, the structured-latent bridge $\mathcal{G}_{\mathrm{L}}$ recovers the per-voxel latents $\{\bm{z_i}\}$ on the fixed structure $\{\bm{p_i}\}$. Each latent is a per-voxel feature encoded by the structured latent encoder $\mathcal{E}$, $\bm{z_i}=\mathcal{E}(\bm{f_i})$, where $\bm{f_i}$ is the aggregation of the asset's multi-view features~\citep{trellis}.

\subsubsection{Source Construction}
The clean asset gives the target $\bm{z_{i,1}}$ directly; the source is the hard part. The degraded input's features encode to latents off the pretrained manifold, since the generator was trained only on clean assets. We therefore build the source $\bm{z_{i,0}}$ (\cref{fig:pipeline}) from the degraded input by encoding its per-voxel feature, realigning it with a light adapter, and attaching a per-voxel confidence,
\begin{equation}
    \bm{z_{i,0}} = \bm{u_i} + \mathcal{A}_\phi(\bm{u_i}) \in \mathbb{R}^{8},
    \quad
    \bm{u_i} =
    \begin{cases}
        \mathcal{E}(\bm{f_i}) & \text{observed}\\
        \bm{0} & \text{unobserved},
    \end{cases}
\end{equation}
where $\bm{u_i}$ is the base latent, and voxels the input never covers take a neutral base latent.

\noindent\textbf{Source adapter} ($\mathcal{A}_\phi$). The pretrained generator models a distribution of clean latents, which an encoded degraded feature may not follow. To better leverage its knowledge, we use a light adapter $\mathcal{A}_\phi$ to align the encoding of the source assets with this distribution. Specifically, we formulate $\mathcal{A}_\phi$ as a zero-initialized residual, so it starts as an identity and is learned only as a correction, instead of retraining the encoder and disturbing the pretrained prior.

\noindent\textbf{Active-voxel confidence} ($w_i$). Since the structured-latent bridge builds on the sparse structure predicted by $\mathcal{G}_{\mathrm{S}}$, a mechanism is needed to deal with the reliability of stage one's prediction. Therefore, we incorporate per-voxel confidence $w_i$, provided by $\mathcal{G}_{\mathrm{S}}$'s soft occupancy probability, and concatenate it to the per-voxel latent. The flow network thus takes $[\bm{z_{i,t}};w_i]$ as input at each step. As with the adapter design, this additional channel enters through a zero-initialized projection, so that it learns to weight each voxel's source by its reliability.

\noindent\textbf{Unobserved voxels in completion.} Denoising and super-resolution observe the whole object, so every voxel carries a feature. Under completion, however, $\mathcal{G}_{\mathrm{S}}$ grows voxels beyond the visible region, and these unobserved voxels have no feature to encode. We assign them a neutral placeholder, $\bm{u_i}=\bm{0}$, and the maximum confidence: an unobserved voxel is not unreliable but empty, and low confidence would suppress the synthesis it requires. A single velocity field thus handles both regimes, \emph{transporting} observed voxels from their corrected input toward the clean target and \emph{synthesizing} unobserved ones from the placeholder.

\subsubsection{Render-Domain Supervision}
The latent objective optimizes the transported latent, but a close latent match does not guarantee sharp decoded appearance. Experiments show that geometry is already well recovered by the latent objective, so we add render-domain supervision for better appearance restoration. Specifically, from the current state we form a one-step estimate of the clean latent, $\hat{\bm{z}}_{i,1}=\bm{z_{i,t}}-t\,v_{\theta_L}(\bm{z_{i,t}},t)$, decode it to 3D Gaussians with the frozen decoder, and render it differentiably against the ground truth under a photometric and perceptual loss, $\mathcal{L}_{\text{render}}=\text{L1}+\lambda_{\text{lp}}\,\text{LPIPS}$, on one randomly sampled view per step.

\subsection{Training and Inference}
\label{subsec:traininf}
The two bridges are trained separately, each regressing its stage's velocity toward $x_0-x_1$ along $x_t=(1-t)\,x_1+t\,x_0$:
\begin{equation}
\begin{aligned}
\mathcal{L}_S&=\mathbb{E}\big\lVert v_{\theta_S}(S_t,t)-(S_0-S_1)\big\rVert^2,\\
\mathcal{L}_L&=\mathbb{E}_{\,i}\big\lVert v_{\theta_L}(\bm{z_{i,t}},t)-(\bm{z_{i,0}}-\bm{z_{i,1}})\big\rVert^2,
\end{aligned}
\end{equation}
with $S_t=(1-t)\,S_1+t\,S_0$ and $\bm{z_{i,t}}=(1-t)\,\bm{z_{i,1}}+t\,\bm{z_{i,0}}$. The structured-latent bridge adds the render term, giving $\mathcal{L}=\mathcal{L}_L+\mathcal{L}_{\text{render}}$. At inference the structured-latent bridge operates on the structure predicted by $\mathcal{G}_{\mathrm{S}}$, which is imperfect, so training on ground-truth structure alone would leave it exposed to an unseen input distribution at test time. To close this gap, we train the structured-latent bridge on a mixture of ground-truth and $\mathcal{G}_{\mathrm{S}}$-predicted structure and feed the per-voxel confidence as an explicit reliability signal, so the confidence channel is exercised over the same range it meets at inference. This conditioning augmentation follows the standard remedy for exposure bias in autoregressive models~\citep{scheduledsampling} and cascaded diffusion~\citep{cascadeddiffusion,imagen}. Both bridges are trained on a mixture of all three degradations with no task label, so at inference a single task-agnostic model restores any of them from the degraded input alone.

During inference, given a degraded asset, $\mathcal{G}_{\mathrm{S}}$ transports the sparse-structure latent and $\mathcal{D}_{\mathrm{S}}$ decodes the active voxels. We build the source on those voxels, and $\mathcal{G}_{\mathrm{L}}$ transports it. The corresponding frozen decoders produce a mesh or 3D Gaussians.

\begin{table*}[t]
\centering\small
\setlength{\tabcolsep}{12pt}
\begin{tabular}{@{}l cc c cc c cc@{}}
\toprule
& \multicolumn{2}{c}{Completion} & & \multicolumn{2}{c}{Denoising} & & \multicolumn{2}{c}{Super-Res.} \\
\cmidrule{2-3}\cmidrule{5-6}\cmidrule{8-9}
Method & CD$\downarrow$ & F@1$\uparrow$ & & CD$\downarrow$ & F@1$\uparrow$ & & CD$\downarrow$ & F@1$\uparrow$ \\
\midrule
GENA3D~\citep{gena3d} & 0.0336 & 0.304 & & \multicolumn{2}{c}{$\times$} & & \multicolumn{2}{c}{$\times$} \\
Amodal3R~\citep{amodal3r} & 0.0229 & 0.439 & & \multicolumn{2}{c}{$\times$} & & \multicolumn{2}{c}{$\times$} \\
TRELLIS~\citep{trellis} & 0.0402 & 0.306 & & \multicolumn{2}{c}{$\times$} & & \multicolumn{2}{c}{$\times$} \\
ScoreDenoise~\citep{scoredenoise} & \multicolumn{2}{c}{$\times$} & & 0.0128 & 0.424 & & \multicolumn{2}{c}{$\times$} \\
P2P-Bridge~\citep{p2pbridge} & \multicolumn{2}{c}{$\times$} & & 0.110 & 0.528 & & \multicolumn{2}{c}{$\times$} \\
DetailGen3D~\citep{detailgen3d} & \multicolumn{2}{c}{$\times$} & & \multicolumn{2}{c}{$\times$} & & 0.0438 & 0.086 \\
\midrule
RePaint-3D & \underline{0.0102} & \underline{0.860} & & \multicolumn{2}{c}{$\times$} & & \multicolumn{2}{c}{$\times$} \\
Palette-3D & 0.0110 & \underline{0.860} & & \underline{0.0054} & \underline{0.930} & & 0.0101 & \underline{0.672} \\
\rowcolor[gray]{0.85} R3DBridge & \textbf{0.0100} & \textbf{0.872} & & \textbf{0.0051} & \textbf{0.934} & & \textbf{0.0099} & \textbf{0.676} \\
\bottomrule
\end{tabular}
\caption{Quantitative comparison of geometry restoration on Toys4k. \textbf{Bold}: best, \underline{underline}: second best; $\times$: task outside a method's scope.}
\label{tab:geometry}
\end{table*}

\begin{table*}[t]
\centering\small
\resizebox{\linewidth}{!}{%
\begin{tabular}{@{}l cccc c cccc c cccc@{}}
\toprule
& \multicolumn{4}{c}{Completion} & & \multicolumn{4}{c}{Denoising} & & \multicolumn{4}{c}{Super-Resolution} \\
\cmidrule{2-5}\cmidrule{7-10}\cmidrule{12-15}
Method & PSNR$\uparrow$ & LPIPS$\downarrow$ & FID$\downarrow$ & CLIP$\uparrow$ & & PSNR$\uparrow$ & LPIPS$\downarrow$ & FID$\downarrow$ & CLIP$\uparrow$ & & PSNR$\uparrow$ & LPIPS$\downarrow$ & FID$\downarrow$ & CLIP$\uparrow$ \\
\midrule
GENA3D~\citep{gena3d} & 14.66 & 0.198 & 36.6 & 0.927 & & \multicolumn{4}{c}{$\times$} & & \multicolumn{4}{c}{$\times$} \\
Amodal3R~\citep{amodal3r} & 15.59 & 0.127 & 30.8 & \underline{0.941} & & \multicolumn{4}{c}{$\times$} & & \multicolumn{4}{c}{$\times$} \\
TRELLIS~\citep{trellis} & 14.97 & 0.159 & 33.3 & 0.936 & & \multicolumn{4}{c}{$\times$} & & \multicolumn{4}{c}{$\times$} \\
\midrule
RePaint-3D & 14.76 & 0.105 & 38.3 & 0.908 & & \multicolumn{4}{c}{$\times$} & & \multicolumn{4}{c}{$\times$} \\
Palette-3D & \underline{20.16} & \underline{0.043} & \underline{23.4} & 0.904 & & \underline{20.47} & \underline{0.046} & \underline{18.7} & \underline{0.970} & & \underline{20.42} & \underline{0.032} & \underline{17.0} & \underline{0.971} \\
\rowcolor[gray]{0.85} R3DBridge & \textbf{22.18} & \textbf{0.034} & \textbf{19.0} & \textbf{0.968} & & \textbf{24.40} & \textbf{0.020} & \textbf{9.9} & \textbf{0.985} & & \textbf{23.75} & \textbf{0.022} & \textbf{11.0} & \textbf{0.984} \\
\bottomrule
\end{tabular}%
}
\caption{Quantitative evaluation of appearance restoration on Toys4k. \textbf{Bold}: best, \underline{underline}: second best. $\times$: task outside a method's scope (geometry-only methods omitted).}
\label{tab:appearance}
\end{table*}

\section{Experiments}
\label{sec:exp}
In this section, we first introduce the experimental settings. Then, we showcase quantitative and qualitative comparisons against per-task prior works and controlled same-backbone baselines. Finally, we conduct detailed ablations to verify the effectiveness of each design component.

\subsection{Experiment Settings}
\noindent\textbf{Datasets and tasks.} We train on a large PBR-textured subset of TexVerse~\citep{texverse} and evaluate on Toys4k~\citep{toys4k} and Google Scanned Objects (GSO)~\citep{gso}. All assets are processed with the TRELLIS~\citep{trellis} preprocessing pipeline, as detailed in the supplementary material. Each task is defined by a source degradation: a carved partial observation (completion), Gaussian position noise on the geometry together with sensor noise on the captured views (denoising), or a coarse low-poly structure with low-resolution appearance (super-resolution).

\noindent\textbf{Implementation.} Both bridges are warm-started from the corresponding TRELLIS image-to-3D generators and fine-tuned on a mixture of all three tasks, while all encoders and decoders stay frozen. The structured-latent bridge is additionally supervised with a render-domain loss. We train for $20{,}000$ steps on $4$ GPUs with AdamW, keep an EMA of the weights (decay $0.999$) for testing, and use $25$ sampling steps per stage at inference. Additional implementation details are given in the supplementary material.

\noindent\textbf{Evaluations.} All evaluation uses the complete two-stage pipeline: the sparse-structure bridge first predicts the active voxels. Then the structured-latent bridge operates on these predictions to produce refined latents, which are decoded to meshes for geometry and 3D Gaussians for appearance. Geometry is evaluated with Chamfer-L1 Distance (CD) and F-score@$1\%$. Appearance is assessed with PSNR and LPIPS for visual consistency, together with Fréchet Inception Distance (FID) and CLIP similarity for generation quality.

\noindent\textbf{Baselines.} We compare two \emph{same-backbone} alternatives: \emph{RePaint-3D}, a training-free latent-inpainting baseline (after RePaint~\citep{repaint}), and \emph{Palette-3D}, a Palette-style~\citep{palette} concat-conditioning scheme that samples the SLAT from noise. Palette-3D uses the same training data and budget as R3DBridge, while RePaint-3D uses the pretrained model without fine-tuning. We further compare against prior task-specific methods: TRELLIS~\citep{trellis}, GENA3D~\citep{gena3d}, and Amodal3R~\citep{amodal3r} for completion, ScoreDenoise~\citep{scoredenoise} and P2P-Bridge~\citep{p2pbridge} for denoising, and DetailGen3D~\citep{detailgen3d} for super-resolution.

\begin{figure*}[t]
\centering
\includegraphics[width=\linewidth]{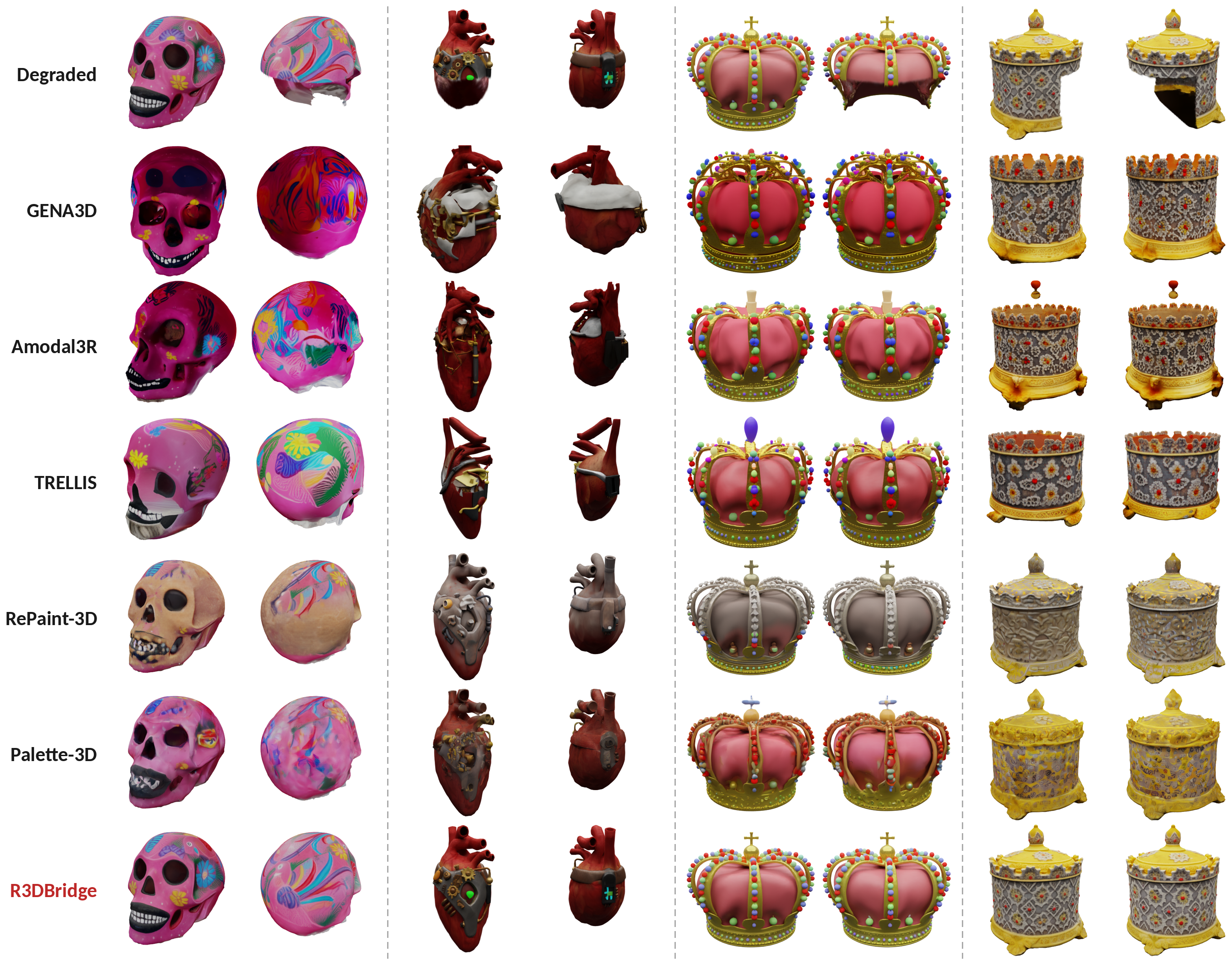}
\caption{\textbf{Qualitative comparison on completion task (appearance).} Decoded 3D Gaussians, with each object shown from two viewpoints under shared cameras. Rows from top to bottom: the degraded input; the task-specific methods GENA3D~\citep{gena3d}, Amodal3R~\citep{amodal3r}, and TRELLIS~\citep{trellis}; the same-backbone baselines RePaint-3D and Palette-3D; and R3DBridge. R3DBridge fills the missing region while preserving the visible content in both shape and texture.}
\label{fig:qual-baseline}
\end{figure*}

\begin{table}[t]
\centering\small
\resizebox{\linewidth}{!}{%
\begin{tabular}{@{}l cc cc@{}}
\toprule
& \multicolumn{2}{c}{Geometry} & \multicolumn{2}{c}{Appearance} \\
\cmidrule(lr){2-3}\cmidrule(lr){4-5}
Configuration & CD$\downarrow$ & F@1$\uparrow$ & PSNR$\uparrow$ & LPIPS$\downarrow$ \\
\midrule
Full model & \textbf{0.0100} & \textbf{0.872} & \textbf{22.18} & \textbf{0.034} \\
\midrule
\quad $-$ source adapter & 0.0103 & 0.867 & 21.07 & 0.041 \\
\quad $-$ active-voxel confidence & 0.0103 & 0.871 & 21.24 & 0.041 \\
\quad $-$ render-domain loss & 0.0103 & 0.871 & 20.95 & 0.044 \\
\quad $-$ warm-start (from scratch) & 0.0114 & 0.855 & 17.25 & 0.056 \\
\bottomrule
\end{tabular}%
}
\caption{Ablation study on the impact of each component under the completion experiment setting. \emph{Full} indicates the complete method, and each subsequent row removes one component.}
\label{tab:ablation}
\end{table}

\begin{table}[t]
\centering\footnotesize
\resizebox{\linewidth}{!}{%
\begin{tabular}{@{}l cc c cccc@{}}
\toprule
& \multicolumn{2}{c}{Geometry} & & \multicolumn{4}{c}{Appearance} \\
\cmidrule(lr){2-3}\cmidrule(lr){5-8}
Method & CD$\downarrow$ & F@1$\uparrow$ & & PSNR$\uparrow$ & LPIPS$\downarrow$ & FID$\downarrow$ & CLIP$\uparrow$ \\
\midrule
\multicolumn{8}{@{}l}{\emph{Completion}}\\
\quad Palette-3D & 0.0113 & 0.864 & & 21.89 & 0.027 & 11.8 & 0.982 \\
\quad R3DBridge & \textbf{0.0107} & \textbf{0.868} & & \textbf{26.01} & \textbf{0.012} & \textbf{6.9} & \textbf{0.992} \\
\midrule
\multicolumn{8}{@{}l}{\emph{Denoising}}\\
\quad Palette-3D & 0.0051 & 0.948 & & 19.80 & 0.042 & 16.9 & 0.973 \\
\quad R3DBridge & \textbf{0.0047} & \textbf{0.951} & & \textbf{23.38} & \textbf{0.025} & \textbf{11.3} & \textbf{0.984} \\
\midrule
\multicolumn{8}{@{}l}{\emph{Super-Resolution}}\\
\quad Palette-3D & 0.0101 & 0.629 & & 19.07 & 0.042 & 15.8 & 0.975 \\
\quad R3DBridge & \textbf{0.0070} & \textbf{0.636} & & \textbf{23.26} & \textbf{0.026} & \textbf{11.4} & \textbf{0.984} \\
\bottomrule
\end{tabular}%
}
\caption{Quantitative results on GSO scanned objects under synthetic degradations across all three tasks. R3DBridge improves on Palette-3D in all reported metrics.}
\label{tab:gso}
\end{table}

\begin{figure*}[t]
\centering
\includegraphics[width=\linewidth]{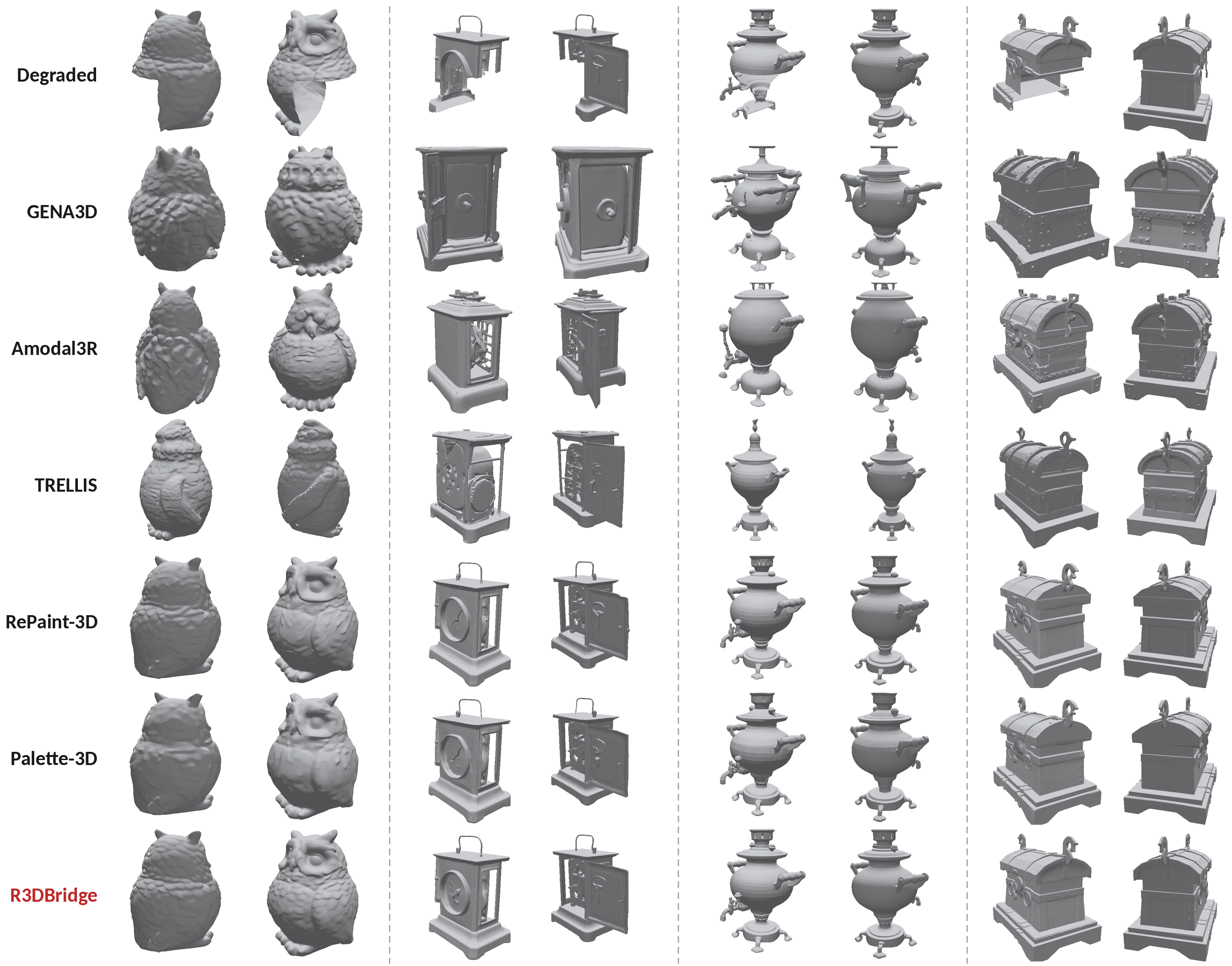}
\caption{\textbf{Qualitative comparison on completion (geometry).} Clay-shaded decoded meshes on a separate set of objects, following the same method rows and two-viewpoint layout as \cref{fig:qual-baseline}. R3DBridge closes the carved region with a coherent surface that matches the object, whereas the baselines leave gaps or reshape the visible geometry.}
\label{fig:qual-baseline-geo}
\end{figure*}

\subsection{Restoration Results}
\label{subsec:family}
\noindent\textbf{Quantitative comparison.} As shown in \cref{tab:geometry,tab:appearance}, R3DBridge is able to solve various restoration tasks on both geometry and appearance, whereas prior 3D-to-3D methods are each specific to one task or one aspect. On completion, R3DBridge stays faithful to the observed asset while filling what is missing: the released SLAT-native methods and TRELLIS reconstruct from a rendered view rather than the observed latent, so they drift from the input, plausible on distributional metrics yet far from it in paired fidelity. On denoising, R3DBridge restores a noisy asset through its two-stage pipeline, whereas the dedicated point-cloud denoisers transfer poorly to the SLAT mesh and recover no appearance at all. On super-resolution, it sharpens a low-poly structure with low-resolution appearance into detailed geometry and texture. In contrast, DetailGen3D, an image-conditioned mesh refiner, transfers poorly to SLAT meshes, and no off-the-shelf refiner exists for the appearance side. The same-backbone RePaint-3D and Palette-3D baselines compare alternative restoration mechanisms and are analyzed in \cref{subsec:ablation}.

\noindent\textbf{Qualitative comparison.} \cref{fig:qual-baseline,fig:qual-baseline-geo} compare completion on complex objects. Regenerating from noise, GENA3D and Amodal3R drift from the input: they recolor the sugar skull with the wrong pattern and strip the mechanical detail from the anatomical heart. TRELLIS reconstructs from a single view and resynthesizes a plausible but different object instead of preserving the input, redrawing the skull's decoration and skewing the carriage clock. The same-backbone RePaint-3D and Palette-3D keep the observed shape but recover a washed-out, less faithful appearance. R3DBridge stays closest to the input in both color and shape, filling the missing regions without disturbing what is already present.

\subsection{Ablations and Analysis}
\label{subsec:ablation}
\noindent\textbf{Transport vs.\ alternative mechanisms.} Our central claim is a design choice: given a degraded asset, transport it rather than regenerate. We test this against the two same-backbone alternatives, \emph{RePaint-3D} and \emph{Palette-3D}. Holding the prior fixed isolates the restoration mechanism, making it a controlled, fair comparison. Each alternative fails in a characteristic way: RePaint-3D hallucinates the unobserved region from the unconditioned prior, recovering the structure yet staying blurry ($14.8$ vs $22.2$ dB PSNR on completion); and Palette-3D, though conditioned on the same degraded latent, samples from noise and thus regenerates the target, discarding the observation it should have kept. R3DBridge matches or exceeds both on every metric in \cref{tab:appearance,tab:geometry}, with the largest margins on appearance ($+2.0$, $+3.9$, and $+3.3$ dB PSNR over Palette-3D on completion, denoising, and super-resolution), precisely where starting from the observation preserves content that regeneration resynthesizes from scratch.

\noindent\textbf{Effect of each component.} \cref{tab:ablation} removes one design element at a time on completion. The pretrained warm-start dominates: training from scratch costs nearly $5$ dB PSNR and degrades geometry the most, confirming that the bridge relies on the generator's 3D prior rather than learning it from the restoration data. The source adapter, render-domain loss, and active-voxel confidence each contribute a smaller gain that is almost entirely on appearance, leaving geometry largely unchanged.

\noindent\textbf{Real-scanned objects evaluation.} To further verify generalization capability beyond synthetic Toys4k, we evaluate on Google Scanned Objects~\citep{gso}, a real scans dataset whose statistics differ from artist-modeled assets. Under the same synthetic degradation protocol, R3DBridge improves over Palette-3D on every task (\cref{tab:gso}). The transport advantage thus extends from artist-modeled assets to scanned objects.

\begin{table}[t]
\centering\small
\resizebox{\linewidth}{!}{%
\begin{tabular}{@{}ll cc cc@{}}
\toprule
& & \multicolumn{2}{c}{Geometry} & \multicolumn{2}{c}{Appearance} \\
\cmidrule(lr){3-4}\cmidrule(lr){5-6}
Task & Setting & CD$\downarrow$ & F@1$\uparrow$ & PSNR$\uparrow$ & LPIPS$\downarrow$ \\
\midrule
Completion & Task-specific        & 0.0099    & 0.874   & 22.57 & 0.032 \\
           & Task-agnostic (ours) & 0.0100 & 0.872 & 22.18 & 0.034 \\
\midrule
Denoising  & Task-specific        & 0.0050    & 0.936   & 24.55 & 0.021 \\
           & Task-agnostic (ours) & 0.0051 & 0.934 & 24.40 & 0.020 \\
\midrule
Super-Res  & Task-specific        & 0.0098    & 0.676   & 23.74 & 0.020 \\
           & Task-agnostic (ours) & 0.0099 & 0.676 & 23.75 & 0.022 \\
\bottomrule
\end{tabular}%
}
\caption{Task-agnostic vs.\ task-specific. A single generalist model versus specialists each trained on a single degradation.}
\label{tab:unif}
\end{table}

\noindent\textbf{Task-agnostic vs.\ task-specific.} We finally ask what unification costs, comparing a single generalist model trained on all three degradations jointly against specialists each trained on one degradation alone in~\cref{tab:unif}. On geometry the two are indistinguishable across all three tasks, with CD and F@1 differing by at most $0.0001$ and $0.002$. On appearance the generalist stays within $0.4$ dB PSNR of the specialists and matches them on super-resolution. This implies that unification is nearly lossless, the source degradation alone tells the model which restoration to apply.

\section{Conclusion}
\label{sec:conclusion}
We presented R3DBridge, which recasts 3D restoration as transport rather than regeneration: it repurposes a pretrained image-to-3D generator into a data-to-data bridge that starts from the degraded asset and carries it to the clean target across both stages of the SLAT representation, casting the bridge on a shared voxel support and building an on-manifold source for the input. A single task-agnostic model restores geometry and appearance across completion, denoising, and super-resolution, and this observation-start transport is consistently more faithful than conditioning-based regeneration on the same backbone. More broadly, a pretrained 3D generator already holds much of what restoration needs and can be turned into a restorer with light adaptation. As our degradations are synthetic, natural next steps are in-the-wild capture with real, unseen noise, inputs that combine several degradations, richer priors for heavily occluded regions, and prompt-based editing through the bridge's optional condition.

{
    \small
    \bibliographystyle{ieeenat_fullname}
    \bibliography{main}
}

\clearpage
\appendix
\section{Implementation Details}
\label{app:impl}
\noindent\textbf{Data preprocessing.} We encode each asset with the TRELLIS pipeline~\citep{trellis}: DINOv2~\citep{dinov2} features from $150$ fixed views are back-projected onto a $64^3$ grid whose occupied cells form the sparse structure, and the features at each active voxel are encoded by the frozen SLAT autoencoder into an $8$-dimensional latent. Training pairs $(O,O^\star)$ come from applying each degradation to clean assets in this pipeline, needing no manual labels.

\noindent\textbf{Degradation operators.} Each task couples a structure with an appearance degradation; we give the ``main'' training severity, which \cref{tab:severity} sweeps around. \emph{Completion:} remove a contiguous slab covering $0.35$ of the occupied extent along a random axis. \emph{Denoising:} add Gaussian position noise ($\sigma{=}1.3$ voxels, $1$ voxel $=1/64$) to the surface points and re-voxelize~\citep{scoredenoise,p2pbridge}, and i.i.d.\ Gaussian sensor noise ($\sigma{=}0.12$ on $[0,1]$ RGB) to the foreground pixels. \emph{Super-resolution:} max-pool the $64^3$ occupancy by $4\times$ to $16^3$ and nearest-upsample back, and downsample each view to $96\times96$ before feature extraction.

\noindent\textbf{Architecture.} Both bridges reuse TRELLIS-image-large's flow transformers: $\mathcal{G}_{\mathrm{S}}$ and $\mathcal{G}_{\mathrm{L}}$ are initialized from the pretrained sparse-structure and structured-latent flows, with all encoders and decoders frozen. $\mathcal{G}_{\mathrm{L}}$ takes a $9$-channel per-voxel input ($8$-dimensional latent plus active-voxel confidence); its source adapter is a zero-initialized residual, so the bridge starts from the pretrained velocity.

\noindent\textbf{Training.} We fine-tune with the TRELLIS flow-matching trainer under a uniform time schedule for $20{,}000$ steps on $4$ GPUs, using AdamW (weight decay $0$), adaptive gradient clipping (max-norm $1.0$ at the $95$th percentile), mixed precision, and an EMA (decay $0.999$) for testing. $\mathcal{G}_{\mathrm{S}}$ uses learning rate $1\!\times\!10^{-4}$; $\mathcal{G}_{\mathrm{L}}$ uses $5\!\times\!10^{-5}$ with two-way gradient accumulation and the render loss $\mathcal{L}_{\text{render}}=\mathrm{L1}+0.1\,\mathrm{LPIPS}$ on one sampled view per step; both use batch size $8$ per GPU.

\noindent\textbf{Data, evaluation, and inference.} We train on a $50$k PBR-textured TexVerse~\citep{texverse} subset and evaluate on $1{,}000$ Toys4k~\citep{toys4k} and $1{,}000$ GSO~\citep{gso} assets, averaging appearance metrics over $16$ views per asset; external baselines use their official code and checkpoints. Each stage is sampled with $25$ Euler steps from $t{=}1$ to $t{=}0$.

\begin{figure*}[!t]
\centering
\includegraphics[width=\linewidth]{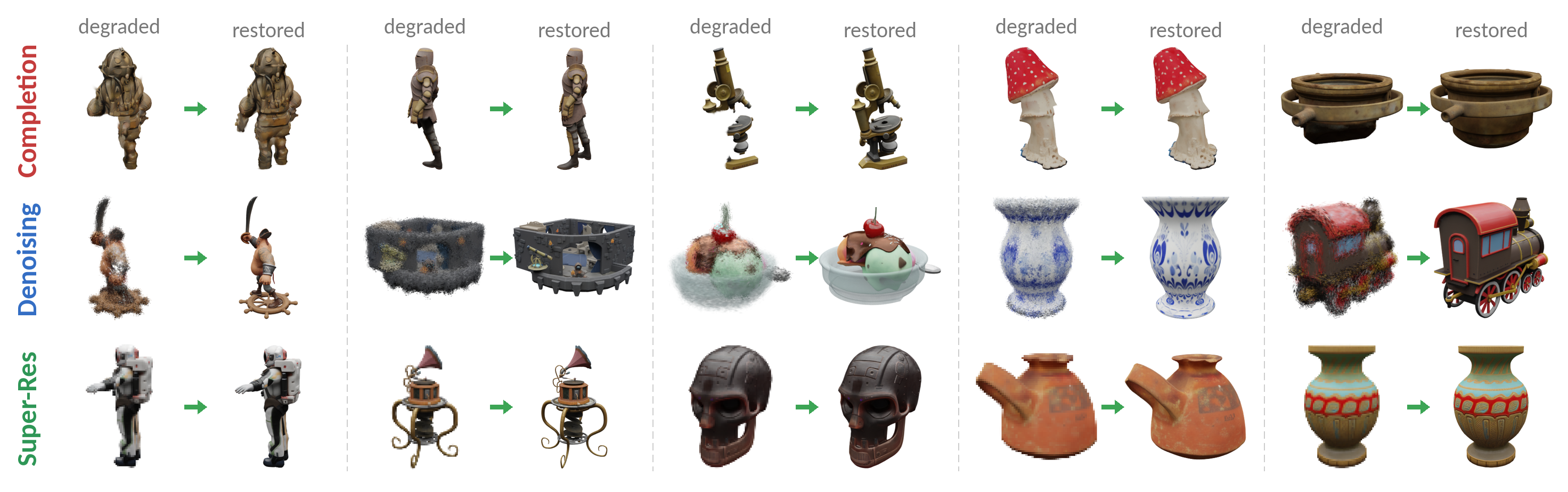}\\[8pt]
\includegraphics[width=\linewidth]{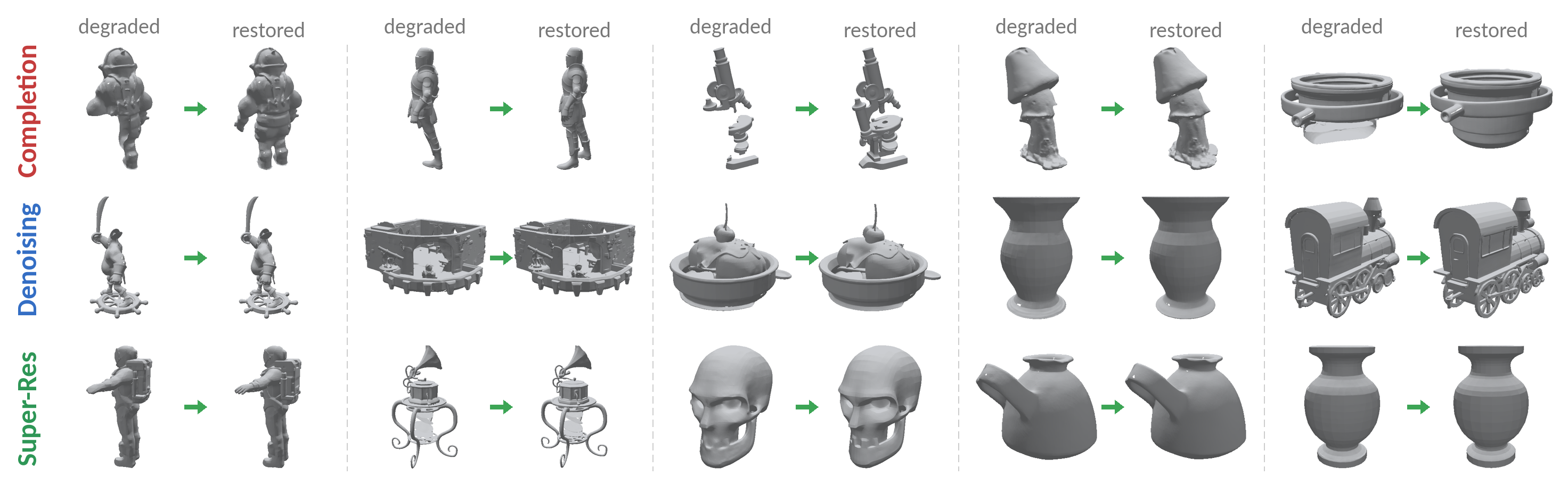}
\caption{\textbf{Additional qualitative results.} R3DBridge restorations across all three tasks (rows: completion, denoising, super-resolution), each object shown as degraded input $\rightarrow$ restored. \emph{Top:} appearance (decoded 3D Gaussians). \emph{Bottom:} geometry (clay-shaded decoded meshes). A single model recovers faithful texture and clean geometry under every degradation.}
\label{fig:qual}
\end{figure*}

\section{Additional Quantitative Results}
\subsection{Predicted vs.\ Oracle Structure}
\label{app:oracle}
To localize the end-to-end error, we replace the predicted sparse structure with the ground-truth active voxels and re-run the structured-latent bridge (\cref{tab:oracle}). Given correct structure, geometry saturates to a near-uniform ceiling across all three tasks and appearance rises further, so the dominant end-to-end error is the stage-1 structure prediction rather than the latent transport or decoding. Geometry converges because the ground-truth occupancy pins the surface and its geometric latent is then easy to recover, whereas appearance retains a per-task residual that the structured-latent bridge must still resolve.

\begin{table}[t]
\centering\small
\resizebox{\linewidth}{!}{%
\begin{tabular}{@{}ll cc cc@{}}
\toprule
& & \multicolumn{2}{c}{Geometry} & \multicolumn{2}{c}{Appearance} \\
\cmidrule(lr){3-4}\cmidrule(lr){5-6}
Task & Structure & CD$\downarrow$ & F@1$\uparrow$ & PSNR$\uparrow$ & LPIPS$\downarrow$ \\
\midrule
Completion & Predicted & 0.0100 & 0.872 & 22.18 & 0.034 \\
           & Oracle    & 0.0038 & 0.983 & 25.92 & 0.018 \\
\midrule
Denoising  & Predicted & 0.0051 & 0.934 & 24.40 & 0.020 \\
           & Oracle    & 0.0038 & 0.983 & 26.50 & 0.011 \\
\midrule
Super-Res  & Predicted & 0.0099 & 0.676 & 23.75 & 0.022 \\
           & Oracle    & 0.0039 & 0.982 & 25.50 & 0.017 \\
\bottomrule
\end{tabular}%
}
\caption{Predicted vs.\ oracle structure. R3DBridge run on predicted versus ground-truth (oracle) sparse structure. Geometry: CD-L1 / F@1; appearance: PSNR / LPIPS.}
\label{tab:oracle}
\end{table}

\subsection{Robustness to Degradation Severity}
\label{app:robustness}
We stress-test robustness by re-degrading the evaluation set at three severities per task and evaluating the deployed R3DBridge model, which is trained only at the ``main'' severity; the milder and more severe levels therefore also probe generalization to \emph{unseen} severity. \cref{tab:severity} reports the result. Appearance quality varies monotonically with severity across all three tasks and holds up well under mild, unseen shifts (a smaller carve for completion, a finer input for super-resolution). At the most severe, far-out-of-distribution levels, namely denoising at twice the training noise and super-resolution from an $8\times$-coarser input, quality drops sharply, marking the limit of single-severity training.

\begin{table}[t]
\centering\footnotesize
\setlength{\tabcolsep}{4pt}
\begin{tabular}{@{}l cccc@{}}
\toprule
Severity & PSNR$\uparrow$ & LPIPS$\downarrow$ & CD$\downarrow$ & F@1$\uparrow$ \\
\midrule
\multicolumn{5}{@{}l}{\emph{Completion} (carve fraction)}\\
\quad $0.20$ (mild)   & 24.07 & 0.025 & 0.0058 & 0.946 \\
\quad $0.35$ (main)   & 22.18 & 0.034 & 0.0100 & 0.872 \\
\quad $0.50$ (severe) & 19.58 & 0.053 & 0.0201 & 0.778 \\
\midrule
\multicolumn{5}{@{}l}{\emph{Denoising} (noise scale)}\\
\quad $0.5\times$ (mild)   & 25.57 & 0.015 & 0.0047 & 0.955 \\
\quad $1\times$ (main)     & 24.40 & 0.020 & 0.0051 & 0.934 \\
\quad $2\times$ (severe)   & 14.00 & 0.172 & 0.0188 & 0.293 \\
\midrule
\multicolumn{5}{@{}l}{\emph{Super-Resolution} (coarsening)}\\
\quad finer   & 25.63 & 0.017 & 0.0102 & 0.580 \\
\quad main    & 23.75 & 0.022 & 0.0099 & 0.676 \\
\quad coarser & 14.81 & 0.179 & 0.0295 & 0.235 \\
\bottomrule
\end{tabular}
\caption{Robustness to degradation severity. The model is trained only at the ``main'' severity; milder and more severe levels are unseen during training.}
\label{tab:severity}
\end{table}

\subsection{Observed vs.\ Synthesized Regions}
\label{app:region}
A full-object appearance score on completion can in principle be inflated by faithfully preserving the observed input, since most pixels already come from the visible part of the asset. To show the gain is not merely copying, we split each rendered view of a completed object into the region that must be \emph{synthesized} (foreground present in the ground truth but absent from the degraded input, i.e.\ the carved-away part) and the \emph{observed} region (present in both), and report masked PSNR/LPIPS separately (\cref{tab:region}). R3DBridge beats Palette-3D in \emph{both} regions, including the synthesized region where copying the input contributes nothing, and it reconstructs the observed region more faithfully, consistent with a bridge preserving known content rather than regenerating it from noise.

\begin{table}[t]
\centering\footnotesize
\setlength{\tabcolsep}{6pt}
\begin{tabular}{@{}l cc@{}}
\toprule
Method & PSNR$\uparrow$ & LPIPS$\downarrow$ \\
\midrule
\multicolumn{3}{@{}l}{\emph{Synthesized region}}\\
\quad Palette-3D & 17.74 & 0.022  \\
\quad R3DBridge & \textbf{18.98} & \textbf{0.017} \\
\midrule
\multicolumn{3}{@{}l}{\emph{Observed region}}\\
\quad Palette-3D & 20.52 & 0.039 \\
\quad R3DBridge & \textbf{22.73} & \textbf{0.030} \\
\midrule
\multicolumn{3}{@{}l}{\emph{Whole object}}\\
\quad Palette-3D & 20.16 & 0.043 \\
\quad R3DBridge & \textbf{22.18} & \textbf{0.034} \\
\bottomrule
\end{tabular}
\caption{Observed vs.\ synthesized regions on completion. Masked per-view PSNR / LPIPS within each region. R3DBridge improves both, including the synthesized region where the input provides no signal.}
\label{tab:region}
\end{table}

\section{Additional Qualitative Results}

\subsection{Per-Task Restoration}
\label{app:qual-geo}
The main paper compares against prior work on completion. Here we show R3DBridge's own restorations across all three tasks. \cref{fig:qual} shows, for the same objects, both appearance (top, decoded 3D Gaussians) and geometry (bottom, clay-shaded decoded meshes): a single model completes the missing region, removes the noise, and sharpens the coarse input, recovering shape as well as texture.

\end{document}